\documentclass[letterpaper, 10 pt, conference]{ieeeconf}  
\usepackage{FG2027}
\usepackage{amsmath,amssymb,graphicx,cite}
\usepackage{makecell}
\FGfinalcopy

\IEEEoverridecommandlockouts                              
\usepackage{amsmath} 
\usepackage{amssymb}  

\usepackage{orcidlink}
\usepackage{pifont}
\newcommand{\cmark}{\ding{51}}
\newcommand{\xmark}{\ding{55}}
\usepackage{microtype}
\usepackage{graphicx}
\usepackage{cleveref}

\usepackage{booktabs}
\usepackage{float}
\usepackage{amsmath}
\usepackage[table]{xcolor}
\usepackage[x11names]{xcolor}
\usepackage{arydshln}
\usepackage{listings}
\usepackage{xcolor}
\usepackage{longtable}
\usepackage{adjustbox}
\usepackage{multirow}
\usepackage{wrapfig}
\usepackage{booktabs}
\usepackage{colortbl}
\usepackage[table]{xcolor}

\def\FGPaperID{9}

\title{\LARGE \textbf{SVD$^{3}$: Singular Value Decomposition for Visual Geometry Model Compression}}

\author{\parbox{16cm}{\centering
    {\large Yusen Peng$^1$, Haoxuan Wang$^2$, Jiachen Tao$^2$, Yasutomo Kawanishi$^3$, Yan Yan$^2$}\\
    {\normalsize
    $^1$ The Ohio State University
    $^2$ University of Illinois at Chicago 
    $^3$ Ritsumeikan University}}
}

\begin{document}

\ifFGfinal
\thispagestyle{empty}
\pagestyle{empty}
\else
\author{Anonymous FG2027 submission\\ Paper ID \FGPaperID \\}
\pagestyle{plain}
\fi
\maketitle

\begin{abstract}
Feed-forward visual geometry models have recently shown remarkable capability in jointly predicting diverse geometric attributes, providing a general geometric foundation for human-centric perception tasks involving people, actions, and their surrounding environments. Yet, this accuracy often comes at a high computational cost, hindering their use in latency-sensitive settings requiring efficient geometric perception of humans and their surrounding scenes. We analyze that linear projections in attention and MLP layers dominate the inference workload, contributing the majority of total FLOPs. In this work, we adapt low-rank weight decomposition to feed-forward visual geometry models using singular value decomposition (SVD), aiming to reduce computational complexity and improve inference efficiency. While SVD offers an effective way to lower both parameter count and FLOPs, we show that fixed-ratio compression is inherently suboptimal, since the importance of singular components varies considerably across input samples. Motivated by this observation, we propose \textbf{SVD$^3$}, a training-free, data-adaptive compression framework for visual geometry models. SVD$^3$ combines entropy-guided rank allocation with input-adaptive retention mapping: the former determines layer-wise low-rank decompositions under a predefined compute budget, while the latter assigns each input a discrete retention ratio based on statistics estimated from a calibration set. Extensive experiments on VGGT and $\pi^3$ show that SVD$^3$ reduces inference cost by over 30\%, with substantially smaller performance degradation than fixed-ratio compression baselines. Source code is included in the supplementary material.
\end{abstract}

\section{Introduction}
\label{sec:intro}
Recent advances in feed-forward visual geometry models have achieved remarkable performance across a wide range of geometric understanding tasks, including depth estimation~\cite{xu2025depthfoundationmodelrecent, yang2024depthanythingunleashingpower,yang2024depthv2, fu2024geowizardunleashingdiffusionpriors}, camera pose estimation~\cite{wang2024dust3rgeometric3dvision, sinha2022sparseposesparseviewcamerapose, xian2025tgraphenhancingsparseviewcamera}, and point cloud reconstruction~\cite{alonso2025moreefficientpointcloud, li2024hyperbolicconstraintpointcloudreconstruction, lee2024rgb2point3dpointcloud}. These fundamental capabilities provide essential geometric information for human-centric applications, where understanding the spatial relationships between people and their surrounding environments is crucial. Models such as VGGT~\cite{VGGT} and $\pi^3$~\cite{Pi3} demonstrate that unified large-scale pretraining can generalize effectively across indoor, outdoor, synthetic, and real-world domains. Unlike optimization-based approaches such as NeRF~\cite{mildenhall2020nerfrepresentingscenesneural} and 3D Gaussian Splatting~\cite{kerbl20233dgaussiansplattingrealtime}, these feed-forward models produce direct predictions in a single forward pass, enabling substantially faster inference. Furthermore, their architectures are amenable to large-scale training, allowing them to scale gracefully to massive datasets and diverse deployment environments.

\begin{table}[ht]
    \centering
    \adjustbox{width=0.9\linewidth}{
    \begin{tabular}{ccccc}
        \toprule
        \textbf{\thead{Method}} & \textbf{\thead{Compression Level}} & \textbf{\thead{Data \\Adaptive?}} & \textbf{\thead{Compatible\\Models}} & \textbf{\thead{Orthogonal \\to \textbf{SVD$^3$}?}} \\
        \midrule
        FastVGGT~\cite{shen2025fastvggttrainingfreeaccelerationvisual} & \cellcolor{orange!10}token (merge) & \cmark & \texttt{VGGT} & \cmark \\
        LiteVGGT~\cite{shu2025litevggtboostingvanillavggt} & \cellcolor{orange!10}token (merge) & \cmark & \texttt{VGGT} & \cmark \\ FlashVGGT~\cite{wang2025flashvggtefficientscalablevisual} & \cellcolor{orange!10}token (resample) & \xmark & \texttt{VGGT} & \cmark \\ QuantVGGT~\cite{feng2025quantizedvisualgeometrygrounded} & \cellcolor{cyan!10}weight (quantize) & \xmark & \texttt{VGGT} & \cmark \\
        \hdashline 
        SVD & \cellcolor{green!10}weight (low-rank) & \xmark & \texttt{VGGT}, $\pi^3$ & -- \\
        W-SVD & \cellcolor{green!10}weight (low-rank) & \xmark & \texttt{VGGT}, $\pi^3$ & -- \\
        \textbf{SVD³} & \cellcolor{green!10}weight (low-rank) & \cmark & \texttt{VGGT}, $\pi^3$ & -- \\
        \bottomrule
    \end{tabular}}
    \caption{Position of our baselines and proposed method \textbf{SVD$^3$}.}
    \vspace{-20pt}
    \label{tab:framing}
\end{table}

However, these feed-forward 3D models comprise numerous attention and MLP layers, and their performance gains come at a substantial computational cost~\cite{shen2025fastvggttrainingfreeaccelerationvisual, shu2025litevggtboostingvanillavggt, wang2025flashvggtefficientscalablevisual}. To address this inference-time bottleneck, some recent methods focus on reducing the number of tokens processed by the model, as shown in \autoref{tab:framing}. For instance, several works~\cite{shen2025fastvggttrainingfreeaccelerationvisual, shu2025litevggtboostingvanillavggt, wang2025flashvggtefficientscalablevisual} exploit token redundancy within these models, proposing to dynamically merge similar tokens and summarize less salient ones to reduce inference computation. Beyond token reduction, model quantization frameworks~\cite{feng2025quantizedvisualgeometrygrounded} have also been proposed to compress feed-forward visual geometry models for inference acceleration.

\begin{figure}[t]
    \centering
    \includegraphics[width=1.0\linewidth]{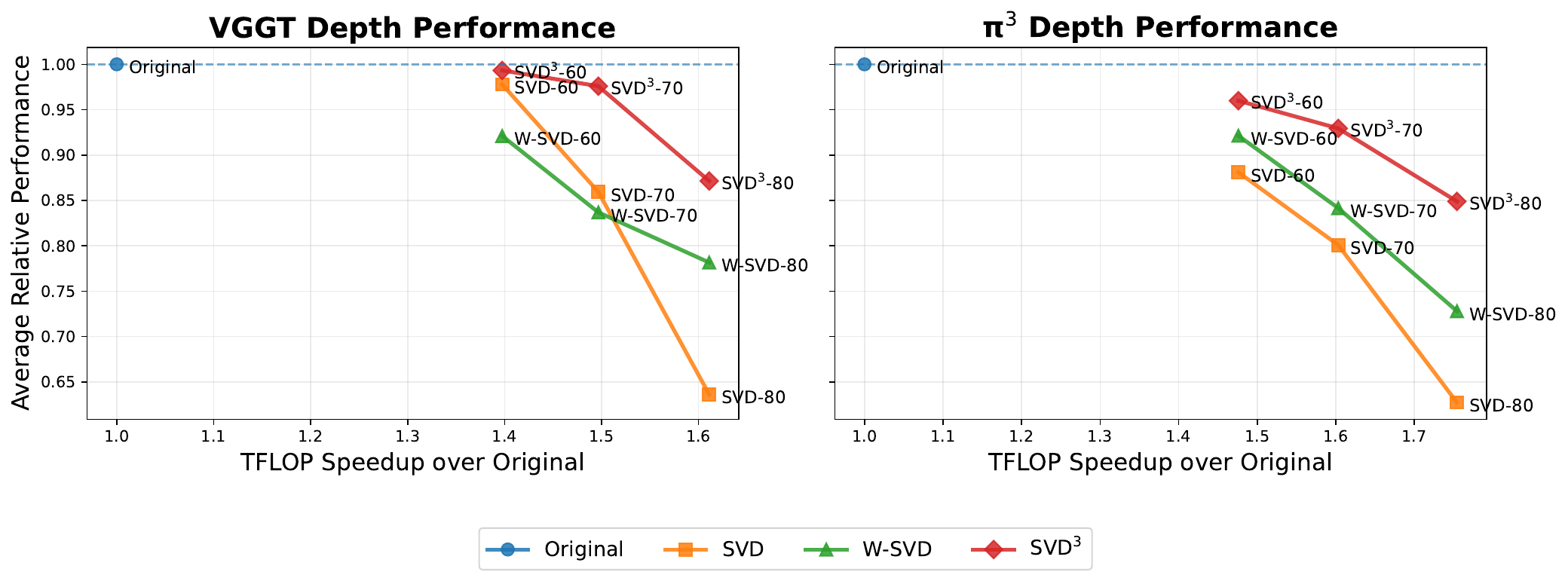}
    \vspace{-20pt}
    \caption{\textbf{Accuracy-efficiency trade-offs for depth estimation on $\pi^3$ and VGGT}. SVD³ consistently achieves higher relative performance than SVD and W-SVD at comparable TFLOP reductions.}
    \vspace{-20pt}
\label{fig:tradeoff}
\end{figure}

Distinct from these approaches, low-rank matrix decomposition offers a principled means of reducing the rank of weight matrices and lowering computational complexity~\cite{ASVD, SVDLLM, wang2025svdllmv2optimizingsingular, ding2025dipsvddualimportanceprotectedsvd, li2025adasvdadaptivesingularvalue}, yet remains underexplored in the context of efficient visual geometry models. We argue that low-rank decomposition holds significant promise for accelerating visual geometry inference for two reasons: (i) visual geometry models are predominantly composed of linear layers that are naturally amenable to decomposition --- as shown in \autoref{tab:param_measure}, linear layers account for the vast majority of parameters in both VGGT and $\pi^3$: 91.65\% and 99.74\%, respectively; and (ii) low-rank decomposition is hardware-agnostic and robust to kernel variations~\cite{jaderberg2014speedingconvolutionalneuralnetworks}. Together, these properties make singular value decomposition (SVD) a natural and compelling solution for accelerating inference in visual geometry models.

However, directly applying SVD to feed-forward visual geometry models is non-trivial. We observe that applying the same degree of low-rank decomposition to different 3D scenes yields substantially different performance degradation. We attribute this to the varying representational demands of different scenes: since SVD compression retains information according to relative importance, inputs with greater complexity inherently require higher representation capacity, and thus benefit from a higher retention ratio. This motivates a data-adaptive compression strategy, as mentioned in \autoref{tab:framing}, that dynamically allocates model capacity based on the 
characteristics of each input sample.

\begin{table}[ht]
\caption{\textbf{Parameter distribution comparison.} The linear layers are the most dominant source of computation.}
\label{tab:param_measure}
\centering
\renewcommand{\arraystretch}{1.05}
\setlength{\tabcolsep}{3pt}
\adjustbox{width=0.9\linewidth}{%
\begin{tabular}{l cc cc}
\toprule
& \multicolumn{2}{c}{\textbf{VGGT}} & \multicolumn{2}{c}{\textbf{$\pi^3$}} \\
\cmidrule(lr){2-3} \cmidrule(lr){4-5}
\textbf{Module} & \textbf{\#Params} & \textbf{\%} & \textbf{\#Params} & \textbf{\%} \\
\midrule
\rowcolor{cyan!10}\textbf{Linear}          & 1151 M & \textbf{91.65\%} & 956 M & \textbf{99.74\%} \\
Conv2d          & 82 M   & 6.56\%  & 603 K & 0.06\%  \\
ConvTranspose2d & 6 M    & 0.50\%  & --    & --      \\
LayerNorm       & 410 K  & 0.03\%  & 318 K & 0.03\%  \\
LayerScale      & 163 K  & 0.01\%  & 12 K  & 0.01\%  \\
\bottomrule
\end{tabular}}
\vspace{-5pt}
\end{table}
To this end, we propose \textbf{SVD$^3$}, a training-free, inference-time adaptive compression framework for feed-forward visual geometry models. We introduce an entropy-guided compression allocation strategy that estimates input complexity via the Shannon entropy of raw pixels. Normalized entropy scores are then mapped to discrete retention regimes, such that the expected retention ratio satisfies a predefined global compute budget derived from a small calibration dataset. At inference time, our dynamic rank allocation strategy assigns each input sample a different effective rank without incurring additional computational overhead or memory cost. Importantly, \autoref{tab:framing} stresses that our approach is also orthogonal to prior token merging~\cite{yang2025fast3r3dreconstruction1000, wang2025flashvggtefficientscalablevisual, shu2025litevggtboostingvanillavggt} and quantization~\cite{feng2025quantizedvisualgeometrygrounded} techniques, as each class of methods addresses a distinct source of computational redundancy. Token merging decreases the number of visual tokens that must be processed, and quantization lowers numerical precision, whereas our method instead reduces the effective rank of weight matrices via adaptive low-rank decomposition. Consequently, these strategies can be seamlessly combined to yield cumulative efficiency improvements.
 
We evaluate our approach on two state-of-the-art visual geometry models, VGGT and $\pi^3$, which our method is seamlessly compatible with (see \autoref{tab:framing}) without relying on model's architectures. We test \textbf{SVD$^3$} across a wide range of benchmarks encompassing depth estimation, camera pose estimation, and point cloud reconstruction. Experimental results demonstrate that SVD$^3$ reduces inference cost by over 30\% while incurring significantly less performance degradation than fixed-ratio alternatives. These findings suggest that aligning model capacity with input complexity yields a simple yet effective strategy for compressing feed-forward visual geometry models.

\noindent Our contributions are summarized as follows:
\begin{itemize}
    \item We identify that a uniform compression ratio leads to inconsistent performance across input samples of varying scene complexity, motivating the need for input-adaptive compression.
    \item We propose \textbf{SVD$^3$}, a data-adaptive low-rank decomposition framework for feed-forward visual geometry models that assigns per-sample compression ratios using raw-pixel Shannon entropy. It adjusts rank at inference time without multiple compressed checkpoints for different retention ratios.
    \item Extensive experiments on two representative feed-forward visual geometry models validate that SVD$^3$ consistently outperforms fixed-ratio baselines across a wide range of tasks and compression settings.
\end{itemize}

\section{Related Work}
\label{sec:related_work}
\subsection{3D Visual Geometry Models}
3D visual geometry models~\cite{VGGT, Pi3, yang2025fast3r3dreconstruction1000, wang2025continuous3dperceptionmodel, zhang2026flarefeedforwardgeometryappearance} have emerged as a promising paradigm for jointly predicting multiple high-quality 3D attributes within a single forward pass. These models are designed to collectively estimate key 3D properties such as point clouds, camera parameters, and depth maps, and are typically trained on large, diverse dataset collections spanning multiple domains. CUT3R~\cite{wang2025continuous3dperceptionmodel} is a recurrent transformer that continuously updates its internal state representation upon each new scene observation. Fast3R~\cite{yang2025fast3r3dreconstruction1000} departs from the recurrent paradigm by processing multiple images in parallel. FLARE~\cite{zhang2026flarefeedforwardgeometryappearance} introduces a cascaded pipeline that first estimates camera pose as an intermediate representation to condition downstream geometric predictions. VGGT~\cite{VGGT} alternates between frame-level local attention and sequence-level global attention to effectively aggregate information across multiple input images. $\pi^3$~\cite{Pi3} achieves permutation-equivariant reconstruction by discarding reference-view bias through the removal of positional embeddings and camera tokens. Despite their strong performance across a wide array of downstream tasks, the large encoder--decoder architectures of these models --- comprising numerous linear layers --- raise significant efficiency concerns when scaling to long-sequence image inputs~\cite{shen2025fastvggttrainingfreeaccelerationvisual, shu2025litevggtboostingvanillavggt, wang2025flashvggtefficientscalablevisual}.

\subsection{Efficient Visual Geometry Learning}
Reducing the number of tokens processed by subsequent layers is a natural and effective strategy for improving inference efficiency and scalability. Several training-free methods have been proposed to prune or merge tokens between layers. FastVGGT~\cite{shen2025fastvggttrainingfreeaccelerationvisual} retains the most salient tokens and merges the remaining ones based on cosine similarity. LiteVGGT~\cite{shu2025litevggtboostingvanillavggt} refines this token merging strategy by quantifying the geometric importance of each token via pixel gradients and token variance. FlashVGGT~\cite{wang2025flashvggtefficientscalablevisual} instead compresses spatial information from each frame into a compact set of descriptor tokens. Beyond token reduction, post-training quantization (PTQ)~\cite{awq, ptq4vit, ptq4dit} offers a complementary route to inference acceleration: QuantVGGT~\cite{feng2025quantizedvisualgeometrygrounded} improves the quantization pipeline by smoothing inter-channel variance and constructing diverse calibration sets. While these methods are effective training-free approaches, the application of low-rank matrix decomposition to visual geometry models remains largely underexplored.

\subsection{Singular Value Decomposition}
SVD approximates a weight matrix $\textbf{W}$ via low-rank factors by minimizing the Frobenius-norm reconstruction error:
$\textbf{W}_k^\star = \arg\min_{\textbf{W}_k} 
\left\lVert \textbf{W}_k - \textbf{W} \right\rVert_F^2,$
where $\textbf{W}_k$ is the rank-$k$ approximation. This property has made SVD an attractive tool for large model compression, particularly for large language models (LLMs).
Rather than compressing weights in isolation, ASVD~\cite{ASVD} incorporates input activations into the decomposition objective, enforcing the compressed layer to preserve the output of the original layer. Given activations $\textbf{X}$ cached from a small calibration set, the objective becomes: $\textbf{W}_k^\star = \arg\min_{\textbf{W}_k}
\left\lVert \textbf{W}_k \textbf{X} - \textbf{W} \textbf{X} \right\rVert_F^2.$
However, ASVD does not guarantee that truncating smaller singular values monotonically reduces the activation-weighted compression loss. SVD-LLM~\cite{SVDLLM} addresses this by introducing truncation-aware data whitening: a whitening matrix $\textbf{S}$ is derived via Cholesky decomposition such that the whitened activation $\textbf{S}^{-1}\textbf{X}$ is orthogonal. SVD is then applied to $\textbf{WS}$, followed by multiplication by $\textbf{S}^{-1}$ to recover the compressed weight $\textbf{W}_k$. SVD-LLM V2~\cite{wang2025svdllmv2optimizingsingular} extends this by assigning layer-wise compression ratios according to a theoretical minimum truncation loss, accounting for varying degrees of weight redundancy across layers. AdaSVD~\cite{li2025adasvdadaptivesingularvalue} instead leverages the similarity between input and output activations to guide compression budget allocation. DipSVD~\cite{ding2025dipsvddualimportanceprotectedsvd} combines Fisher sensitivity and effective rank as dual compressibility heuristics for more robust layer-wise compression. Despite these advances, all existing SVD methods are \emph{sample-agnostic}: they apply a fixed compression budget uniformly across all inputs, ignoring the varying scene complexity of individual samples.

\section{Methodology}

\begin{figure*}[ht]
    \centering    
    \includegraphics[width=0.95\linewidth]{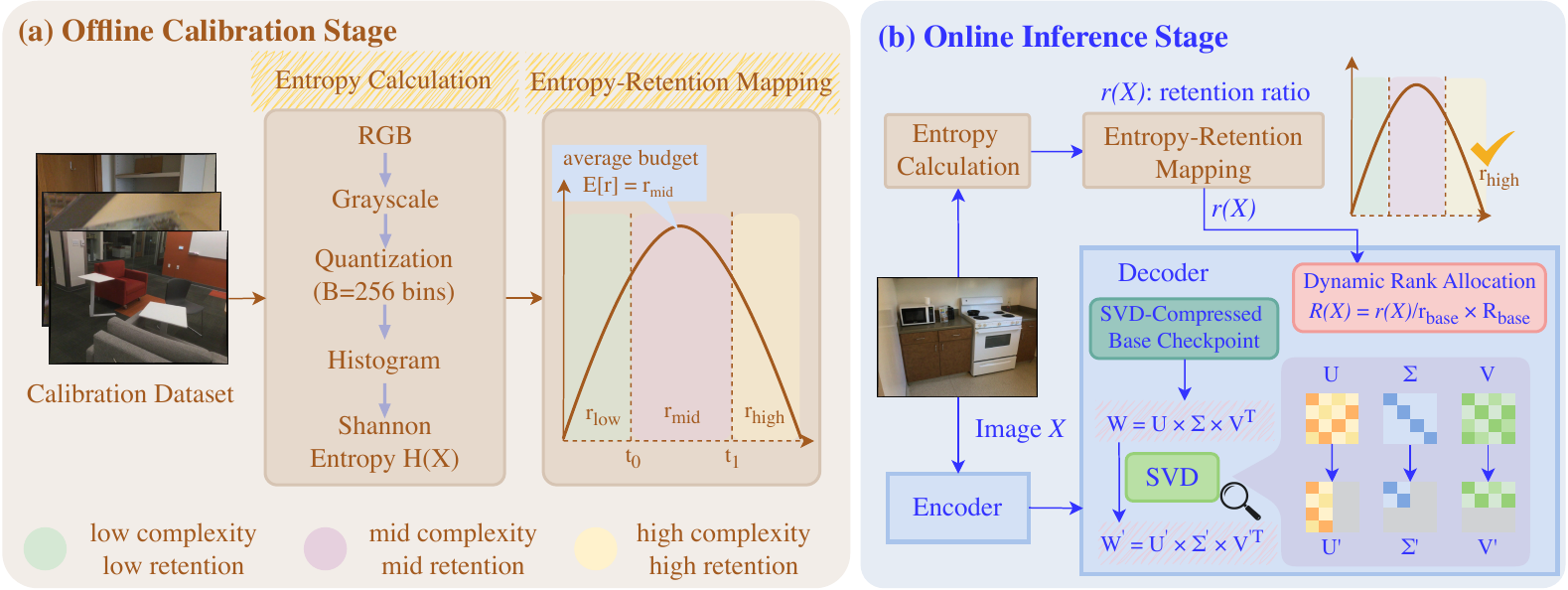}
    \vspace{-5pt}
    \caption{\textbf{SVD$^3$ pipeline}. \textcolor[HTML]{A35A1F}{\textbf{(a) Offline Calibration Stage.}} Input complexity is estimated via normalized raw-pixel entropy on a calibration set. Learned thresholds partition inputs into low/medium/high regimes with predefined average retention ratios. \textcolor[HTML]{3333FF}{\textbf{(b) Online Inference Stage.}} At inference, each input sample first computes its normalized entropy score to determine its retention level; after encoding, the decoder dynamically adjusts its effective rank by further slicing the SVD-decomposed weight matrices.}
    \label{fig:arch}
    \vspace{-20pt}
\end{figure*}

\subsection{Preliminary}
\label{sec:preliminary}
Given a weight matrix $\textbf{W}\in \mathbb{R}^{m \times n}$, SVD factorizes 
it into three components:
\begin{equation}
    \textbf{W} = \textbf{U} \mathbf{\Sigma} \textbf{V}^{\top},
\end{equation}
where $\textbf{U}$ and $\textbf{V}$ are the matrices of left and right singular 
vectors, respectively, and $\mathbf{\Sigma}$ is a diagonal matrix whose 
entries are the singular values, encoding the relative importance of each 
component of $\textbf{W}$. Given a predefined retention ratio 
$\alpha \in (0, 1)$ --- the fraction of parameters to retain --- the 
corresponding rank $r$ is determined by:
\begin{equation}
\alpha = \frac{r(m + n)}{m \times n}.
\end{equation}
The compressed weight matrix $\textbf{W}'$ is then obtained by truncating the 
smallest singular values:
\begin{equation}
\textbf{W}' = \textbf{U}\operatorname{Trunc}_{r}(\mathbf{\Sigma})\textbf{V}^{\top},
\end{equation}
where $\operatorname{Trunc}_{r}(\cdot)$ retains only the top-$r$ singular values 
and zeros out the rest.

To guarantee a theoretical minimum truncation loss at each layer, 
SVD-LLM~\cite{SVDLLM} proposes truncation-aware data whitening, which aligns 
the truncated singular values with the directions of minimal compression loss. 
Specifically, a whitening matrix $\textbf{S}$ is computed from input activations 
$\textbf{X}$ collected on a small calibration dataset, such that the whitened 
activation $\textbf{S}^{-1}\textbf{X}$ is orthogonal:
\begin{equation}
(\textbf{S}^{-1}\textbf{X})(\textbf{S}^{-1}\textbf{X})^{\top} 
= \textbf{S}^{-1}\textbf{X}\textbf{X}^{\top}(\textbf{S}^{-1})^{\top} = \textbf{I}.
\end{equation}
This reduces to $\textbf{S}\textbf{S}^{\top} = \textbf{X}\textbf{X}^{\top}$, 
which can be solved efficiently via Cholesky decomposition. SVD is then applied 
to the whitened weight matrix $\textbf{W}\textbf{S}$, and the compressed weight 
$\textbf{W}'$ is recovered by inverting the whitening transform:
\begin{equation}
\textbf{W}' = \textbf{U}'\operatorname{Trunc}_{r}(\mathbf{\Sigma})
\textbf{V}^{'\top}\textbf{S}^{-1}.
\end{equation}

\subsection{One Compression Ratio Does Not Fit All}

To evaluate whether a fixed compression ratio yields robust performance across diverse inputs, we apply both standard SVD and whitening-based SVD (W-SVD) to compress the weight matrices of the $\pi^3$ decoder and measure monocular depth estimation performance on multiple benchmarks~\cite{sintel, bonn, kitti}. As illustrated in \autoref{fig:tradeoff}, both approaches display a clear trade-off between accuracy and efficiency: stronger compression enhances computational efficiency but causes marked, and often irregular, performance drops on both VGGT and $\pi^3$. This effect arises because a uniform compression ratio is applied to every sample, even though they differ in visual complexity and information density. These observations motivate \textbf{SVD$^3$}, a data-adaptive SVD framework that dynamically allocates sample-specific compression ratios according to input complexity, achieving more favorable accuracy-efficiency trade-offs.

\subsection{SVD$^3$}
Given that a uniform fixed compression ratio fails to generalize across input samples of varying complexity, we propose \textbf{SVD$^3$}, a training-free, data-adaptive SVD compression framework. As illustrated in \autoref{fig:arch}, SVD$^3$ operates in two stages. During calibration, a small set of reference images is used to estimate input complexity via normalized raw-pixel entropy, and entropy thresholds are determined to partition inputs into discrete complexity regimes (low, medium, and high), each associated with a predefined retention ratio. At inference time, each input sample first computes its normalized entropy score to determine its assigned retention regime; the decoder then dynamically adjusts its effective rank by slicing the pre-decomposed weight matrices to match the corresponding retention ratio. Each component is described in detail in the following subsections.
\subsubsection{Offline Calibration} As illustrated in \autoref{fig:arch}, we first construct a small calibration dataset of RGB images to estimate per-sample input complexity. Given an RGB image $\textbf{X} \in \mathbb{R}^{3 \times H \times W}$ with pixel values normalized to $[0,1]$, we convert it to a grayscale image $G(h,w)$ and uniformly quantize it into $B$ discrete bins:
\begin{equation}
Q(h,w) = \left\lfloor G(h,w)\,(B-1) \right\rfloor.
\end{equation}
We adopt $B=256$ histogram bins to align with the standard 8-bit image intensity range. This choice provides a sufficiently fine-grained approximation of the grayscale intensity distribution. The pixel intensity histogram is:
\begin{equation}
p_i = \frac{1}{HW} \sum_{h,w} \mathbb{I}\bigl[Q(h,w) = i\bigr],
\quad i = 0,\dots,B-1,
\end{equation}
where $\mathbb{I}[\cdot]$ is the indicator function. The pixel-level Shannon entropy of the input is then defined as:
\begin{equation}
H(\textbf{X}) = - \sum_{i=0}^{B-1} p_i \log_2 p_i.
\end{equation}
This entropy serves as a simple yet effective proxy for scene complexity, and is used to assign an adaptive compression ratio to each input sample. Importantly, our method does not require a highly precise estimator; rather, it only relies on a computationally inexpensive heuristic that sufficiently correlates with inference complexity to enable data-adaptive rank allocation. In order to enable data-adaptive compression while maintaining a fixed average compute budget, we map each per-image entropy score to a discrete retention ratio, as illustrated in \autoref{fig:arch}. Raw-pixel entropy serves as a proxy for input complexity, and is quantized into a small set of predefined retention levels whose expected value is constrained to match a target budget under the 
calibration distribution.

\begin{table*}[t]
\centering
\caption{\textbf{Monocular Depth Estimation results.} We report GFLOPs, Rel, and $\delta<1.25$. The \colorbox[HTML]{E4F9F9}{\textbf{best}} results are highlighted.}
\label{tab:monodepth}
\renewcommand{\arraystretch}{1.05}
\setlength{\tabcolsep}{3pt}
\resizebox{\textwidth}{!}{%
\begin{tabular}{cl c cc cc cc c cc cc cc}
\toprule
& & \multicolumn{7}{c}{\textbf{VGGT}} & \multicolumn{7}{c}{\textbf{$\pi^3$}} \\
\cmidrule(lr){3-9} \cmidrule(lr){10-16}
& & & \multicolumn{2}{c}{\textbf{Sintel}} & \multicolumn{2}{c}{\textbf{Bonn}} & \multicolumn{2}{c}{\textbf{KITTI}} & & \multicolumn{2}{c}{\textbf{Sintel}} & \multicolumn{2}{c}{\textbf{Bonn}} & \multicolumn{2}{c}{\textbf{KITTI}} \\
\cmidrule(lr){4-5} \cmidrule(lr){6-7} \cmidrule(lr){8-9} \cmidrule(lr){11-12} \cmidrule(lr){13-14} \cmidrule(lr){15-16}
$\alpha$ & \textbf{Method} & \textbf{GFLOPs} & Rel$\downarrow$ & $\delta\!<\!1.25$$\uparrow$ & Rel$\downarrow$ & $\delta\!<\!1.25$$\uparrow$ & Rel$\downarrow$ & $\delta\!<\!1.25$$\uparrow$ & \textbf{GFLOPs} & Rel$\downarrow$ & $\delta\!<\!1.25$$\uparrow$ & Rel$\downarrow$ & $\delta\!<\!1.25$$\uparrow$ & Rel$\downarrow$ & $\delta\!<\!1.25$$\uparrow$ \\
\midrule
-- & Original & 293.65 & 0.3325 & 0.6012 & 0.0514 & 0.9722 & 0.0834 & 0.9455 & 249.70 & 0.2796 & 0.6164 & 0.0482 & 0.9736 & 0.0591 & 0.9708 \\
\midrule
\multirow{4}{*}{60\%}
 & SVD                     & 198.95 & 0.4011 & 0.5716 & 0.0580 & \cellcolor[HTML]{E4F9F9}{\textbf{0.9670}} & 0.1233 & 0.8972 & 178.67 & \cellcolor[HTML]{E4F9F9}{\textbf{0.2681}} & \cellcolor[HTML]{E4F9F9}{\textbf{0.6607}} & 0.0496 & \cellcolor[HTML]{E4F9F9}{\textbf{0.9752}} & 0.0748 & 0.9595 \\
 & W-SVD                   & 198.95 & 0.3529 & 0.5932 & 0.0591 & 0.9391 & 0.1053 & 0.9183 & 178.67 & 0.3156 & 0.6134 & 0.0540 & 0.9603 & 0.0754 & 0.9538 \\
 & \textbf{SVD$^3$}           & 198.95 & \cellcolor[HTML]{E4F9F9}{\textbf{0.3339}} & \cellcolor[HTML]{E4F9F9}{\textbf{0.6012}} & \cellcolor[HTML]{E4F9F9}{\textbf{0.0541}} & 0.9648 & \cellcolor[HTML]{E4F9F9}{\textbf{0.0990}} & \cellcolor[HTML]{E4F9F9}{\textbf{0.9251}} & 178.67 & 0.2706 & 0.6335 & \cellcolor[HTML]{E4F9F9}{\textbf{0.0497}} & 0.9749 & \cellcolor[HTML]{E4F9F9}{\textbf{0.0634}} & \cellcolor[HTML]{E4F9F9}{\textbf{0.9661}} \\
\midrule
\multirow{4}{*}{70\%}
 & SVD                   & 183.17 & 0.4093 & 0.5647 & 0.0772 & 0.9526 & 0.1538 & 0.8181 & 166.84 & 0.3099 & 0.6278 & 0.0640 & 0.9626 & 0.1088 & 0.9231 \\
 & W-SVD                   & 183.17 & 0.3916 & 0.5573 & 0.0661 & 0.9284 & 0.1334 & 0.8656 & 166.84 & 0.3377 & 0.6066 & 0.0679 & 0.9131 & 0.0986 & 0.9339 \\
 & \textbf{SVD$^3$}           & 183.17 & \cellcolor[HTML]{E4F9F9}{\textbf{0.3539}} & \cellcolor[HTML]{E4F9F9}{\textbf{0.5935}} & \cellcolor[HTML]{E4F9F9}{\textbf{0.0577}} & \cellcolor[HTML]{E4F9F9}{\textbf{0.9670}} & \cellcolor[HTML]{E4F9F9}{\textbf{0.1052}} & \cellcolor[HTML]{E4F9F9}{\textbf{0.9184}} & 166.84 & \cellcolor[HTML]{E4F9F9}{\textbf{0.2687}} & \cellcolor[HTML]{E4F9F9}{\textbf{0.6603}} & \cellcolor[HTML]{E4F9F9}{\textbf{0.0497}} & \cellcolor[HTML]{E4F9F9}{\textbf{0.9752}} & \cellcolor[HTML]{E4F9F9}{\textbf{0.0754}} & \cellcolor[HTML]{E4F9F9}{\textbf{0.9597}} \\
\midrule
\multirow{4}{*}{80\%}
 & SVD                   & 167.39 & 0.4755 & 0.5002 & 0.1595 & 0.7739 & 0.2026 & 0.6644 & 155.00 & 0.3969 & 0.5643 & 0.1252 & 0.8183 & 0.1989 & 0.6549 \\
 & W-SVD                   & 167.39 & 0.4237 & 0.5262 & 0.0745 & 0.9424 & 0.2147 & 0.6243 & 155.00 & 0.3409 & 0.5902 & 0.0657 & 0.9398 & 0.1531 & 0.8027 \\
 & \textbf{SVD$^3$}           & 167.39 & \cellcolor[HTML]{E4F9F9}{\textbf{0.3932}} & \cellcolor[HTML]{E4F9F9}{\textbf{0.5703}} & \cellcolor[HTML]{E4F9F9}{\textbf{0.0661}} & \cellcolor[HTML]{E4F9F9}{\textbf{0.9527}} & \cellcolor[HTML]{E4F9F9}{\textbf{0.1333}} & \cellcolor[HTML]{E4F9F9}{\textbf{0.8661}} & 155.00 & \cellcolor[HTML]{E4F9F9}{\textbf{0.3090}} & \cellcolor[HTML]{E4F9F9}{\textbf{0.6272}} & \cellcolor[HTML]{E4F9F9}{\textbf{0.0639}} & \cellcolor[HTML]{E4F9F9}{\textbf{0.9627}} & \cellcolor[HTML]{E4F9F9}{\textbf{0.0984}} & \cellcolor[HTML]{E4F9F9}{\textbf{0.9341}} \\
\bottomrule
\end{tabular}}
\end{table*}

Formally, rather than thresholding raw entropy values directly, we first normalize entropy scores computed on the calibration dataset. Specifically, we compute the 5th and 95th percentiles of the calibration entropy distribution, denoted $p_5$ and $p_{95}$, and map each score to a normalized value:
\begin{equation}
s_{\mathrm{norm}}(\mathbf{X}) = \mathrm{clip}\!\left(
\frac{H(\mathbf{X}) - p_5}{p_{95} - p_5},\, 0,\, 1\right).
\end{equation}
We then determine two thresholds $t_0 < t_1$ that partition the normalized entropy distribution into three regimes: low, medium, and high. The thresholds are set as symmetric quantiles of the calibration distribution: given a user-specified tail fraction $\alpha \in (0, 0.5)$, we set $t_0 = Q_{\alpha}(s_{\mathrm{norm}})$ and $t_1 = Q_{1-\alpha}(s_{\mathrm{norm}})$, where $Q_q(\cdot)$ denotes the $q$-th quantile. By construction, a fraction $\alpha$ of calibration samples fall into the low-entropy regime, a fraction $\alpha$ into the high-entropy regime, and the remaining $1 - 2\alpha$ into the medium-entropy regime. Importantly, we do not adjust $\alpha$ across datasets, tasks, or hardware platforms. In all experiments, we simply set $\alpha = 0.25$, which induces a stable split into low-, medium-, and high-entropy samples. We observe that this straightforward, fixed partition already offers sufficient diversity and eliminates the need for dataset-specific hyperparameter tuning. Each regime is assigned a fixed retention ratio $\{r_{\text{low}},\, r_{\text{mid}},\, r_{\text{high}}\}$, corresponding to aggressive, moderate, and conservative compression, respectively. The resulting mapping assigns a retention ratio to each input as follows:
\begin{equation}
r(\mathbf{X}) =
\begin{cases}
r_{\text{low}}, & s_{\mathrm{norm}}(\mathbf{X}) \le t_0, \\
r_{\text{mid}}, & t_0 < s_{\mathrm{norm}}(\mathbf{X}) < t_1, \\
r_{\text{high}}, & s_{\mathrm{norm}}(\mathbf{X}) \ge t_1.
\end{cases}
\end{equation}
Concrete examples of entropy-guided ratio assignment are provided in the supplementary material. By design, this construction enforces a fixed expected retention ratio under the calibration distribution:
\begin{equation}
\mathbb{E}[r] = \alpha\, r_{\text{low}} + (1 - 2\alpha)\, r_{\text{mid}} + 
\alpha\, r_{\text{high}} = r_{\text{mid}},
\end{equation}
where the constraint $r_{\text{low}} + r_{\text{high}} = 2r_{\text{mid}}$ ensures budget compliance. Consequently, while individual samples are compressed adaptively according to their complexity, the average retention ratio over the calibration distribution is guaranteed to equal the target budget $r_{\text{mid}}$.

\subsubsection{Online Inference.}
At inference time, for each input image $\mathbf{X}$, we first compute its normalized entropy score as a lightweight proxy for visual complexity. Based on the pre-determined thresholds $t_0$ and $t_1$, the entropy score is mapped to one of three discrete retention ratios $\{r_{\text{low}},\, r_{\text{mid}},\, r_{\text{high}}\}$, as described in the previous subsection. Given the assigned retention ratio $r(\mathbf{X})$, the decoder dynamically adjusts its effective rank by slicing the pre-decomposed weight matrices accordingly.

Concretely, we maintain a single SVD-compressed model checkpoint with a base retention ratio $r_{\text{base}}$, where $r_{\text{base}} \ge r_{\text{high}}$, and denote the corresponding rank of any weight matrix in this checkpoint as $R_{\text{base}}$. Importantly, this checkpoint is \textit{already heavily compressed} compared to the original dense model, because $r_{\mathrm{base}} \ll 1$. In practice, we simply choose
$r_{\mathrm{base}} = r_{\mathrm{high}} + 0.1$,
which effectively removes the need to keep a copy of the full uncompressed model. The effective rank for input $\mathbf{X}$ is computed as:
\begin{equation}
R(\mathbf{X}) = \Bigl\lfloor \frac{r(\mathbf{X})}{r_{\text{base}}}\,
R_{\text{base}} \Bigr\rceil, \quad 1 \le R(\mathbf{X}) \le R_{\text{base}}.
\end{equation}
The input-adaptive compressed weight matrix is then obtained by retaining only the top-$R(\mathbf{X})$ components:
\begin{equation}
\mathbf{U}_{\text{base}}[:, :R(\mathbf{X})]\,
\mathbf{\Sigma}_{\text{base}}[:R(\mathbf{X}), :R(\mathbf{X})]\,
\mathbf{V}_{\text{base}}[:R(\mathbf{X}), :]^{\top},
\end{equation}
where $\mathbf{U}_{\text{base}}$, $\mathbf{\Sigma}_{\text{base}}$, and $\mathbf{V}_{\text{base}}$ are the left singular vectors, singular values, and right singular vectors of the base compressed weight matrix, satisfying $\mathbf{W} \approx \mathbf{U}_{\text{base}}\mathbf{\Sigma}_{\text{base}}
\mathbf{V}_{\text{base}}^{\top}$. Importantly, by dynamically adjusting the effective rank at inference time from a single checkpoint, our approach eliminates the need to store multiple compressed models for different retention ratios.

\section{Experiments}
\subsection{Experiment Setup}
\subsubsection{Calibration Dataset} We randomly collect 256 samples from ScanNet V2~\cite{scannetV2} for data whitening with the random seed set to 3. Similar to SVD-LLM~\cite{SVDLLM}, we choose to only sample a moderate number of images, which is proved to be enough for obtaining the whitening matrix $S$: increasing the calibration set size beyond 256 produces negligible changes in the learned entropy thresholds and downstream performance. All images are resized to $224\times224$. We use the exact same calibration dataset for budget-forcing and threshold learning.

\subsubsection{Implementation Details}
In order to preserve accurate image embeddings we decide to apply singular value decomposition (SVD) on the decoder's weights while keeping the encoder intact. We evaluate our proposed method on both VGGT and $\pi^3$. Specifically, for $\pi^3$, we decompose 144 linear layers across all 36 decoder layers. For VGGT, we target 192 linear layers spanning all 24 frame-level blocks and 24 global-level blocks in its aggregator (i.e., decoder). These layers include the QKV projections, attention output projections, and the two fully connected layers in each MLP block.

\subsubsection{Evaluation metrics}
For depth prediction, we adopt Absolute Relative Error (Rel) and accuracy under threshold $\delta < 1.25$. The former measures the average relative deviation between the predicted depth and the ground-truth depth, while the later evaluates the percentage of pixels whose predicted depth is sufficiently close to the ground truth. 
For camera pose estimation, we adopt three standard metrics: Absolute Trajectory Error (ATE), Relative Pose Error in translation (RPE-t), and Relative Pose Error in rotation (RPE-r). ATE measures the global alignment error between the predicted and ground-truth trajectories, reflecting overall pose consistency. RPE-t evaluates local translational drift between consecutive frames, while RPE-r measures the corresponding rotational drift. For point cloud reconstruction, we adopt reconstruction accuracy (Acc), completeness (Comp), and normal consistency (NC). Accuracy measures the average distance from reconstructed points to the ground-truth surface, reflecting global geometric precision. Completeness evaluates how well the reconstructed surface covers the ground-truth geometry. Normal consistency measures the alignment between predicted and ground-truth surface normals, capturing local structural fidelity. For efficiency quantification, we calculate the GFLOPs, measured in terms of a single forward pass over a single input image.

\subsection{Results}

In this subsection, we present our results across three downstream tasks: depth estimation (including monocular depth and video depth); camera pose estimation; point cloud reconstruction (including sparse scene reconstruction and dense scene reconstruction). We compare our method with two baselines introduced in the previous \autoref{sec:preliminary}: plain SVD and truncation-aware whitening SVD. To ensure the fair evaluation of the generalizability of our proposed approach, we report results across two 3D vision geometry models (i.e., VGGT and $\pi^3$~\cite{VGGT}) under three different computational budgets: 60\%, 70\%, and 80\%.

\begin{table*}[t]
\centering
\caption{\textbf{Video Depth Estimation results.} We report GFLOPs, Rel, and $\delta<1.25$. The \colorbox[HTML]{E4F9F9}{\textbf{best}} results are highlighted.}
\label{tab:videodepth}
\renewcommand{\arraystretch}{1.05}
\setlength{\tabcolsep}{3pt}
\resizebox{\textwidth}{!}{%
\begin{tabular}{cl c cc cc cc c cc cc cc}
\toprule
& & \multicolumn{7}{c}{\textbf{VGGT}} & \multicolumn{7}{c}{\textbf{$\pi^3$}} \\
\cmidrule(lr){3-9} \cmidrule(lr){10-16}
& & & \multicolumn{2}{c}{\textbf{Sintel}} & \multicolumn{2}{c}{\textbf{Bonn}} & \multicolumn{2}{c}{\textbf{KITTI}} & & \multicolumn{2}{c}{\textbf{Sintel}} & \multicolumn{2}{c}{\textbf{Bonn}} & \multicolumn{2}{c}{\textbf{KITTI}} \\
\cmidrule(lr){4-5} \cmidrule(lr){6-7} \cmidrule(lr){8-9} \cmidrule(lr){11-12} \cmidrule(lr){13-14} \cmidrule(lr){15-16}
$\alpha$ & \textbf{Model} & \textbf{GFLOPs} & Rel$\downarrow$ & $\delta\!<\!1.25$$\uparrow$ & Rel$\downarrow$ & $\delta\!<\!1.25$$\uparrow$ & Rel$\downarrow$ & $\delta\!<\!1.25$$\uparrow$ & \textbf{GFLOPs} & Rel$\downarrow$ & $\delta\!<\!1.25$$\uparrow$ & Rel$\downarrow$ & $\delta\!<\!1.25$$\uparrow$ & Rel$\downarrow$ & $\delta\!<\!1.25$$\uparrow$ \\
\midrule
- & Original & 293.65 & 0.2277 & 0.6844 & 0.0503 & 0.9711 & 0.0538 & 0.9668 & 249.70 & 0.2106 & 0.7272 & 0.0438 & 0.9753 & 0.0366 & 0.9853 \\
\midrule
\multirow{4}{*}{60\%}
 & SVD                     & 198.95 & \cellcolor[HTML]{E4F9F9}{\textbf{0.2610}} & 0.6574 & 0.0551 & \cellcolor[HTML]{E4F9F9}{\textbf{0.9763}} & 0.0783 & 0.9408 & 178.67 & 0.2081 & 0.6763 & 0.0577 & 0.9744 & 0.0784 & 0.9397 \\
 & W-SVD                   & 198.95 & 0.3276 & 0.6362 & 0.0686 & 0.9053 & 0.0802 & 0.9370 & 178.67 & 0.2215 & 0.6621 & 0.0461 & 0.9801 & 0.0582 & 0.9757 \\
 & \textbf{SVD$^3$}           & 198.95 & 0.2645 & \cellcolor[HTML]{E4F9F9}{\textbf{0.6766}} & \cellcolor[HTML]{E4F9F9}{\textbf{0.0500}} & 0.9707 & \cellcolor[HTML]{E4F9F9}{\textbf{0.0662}} & \cellcolor[HTML]{E4F9F9}{\textbf{0.9565}} & 178.67 & \cellcolor[HTML]{E4F9F9}{\textbf{0.2034}} & \cellcolor[HTML]{E4F9F9}{\textbf{0.7296}} & \cellcolor[HTML]{E4F9F9}{\textbf{0.0436}} & \cellcolor[HTML]{E4F9F9}{\textbf{0.9795}} & \cellcolor[HTML]{E4F9F9}{\textbf{0.0427}} & \cellcolor[HTML]{E4F9F9}{\textbf{0.9829}} \\
\midrule
\multirow{4}{*}{70\%}
 & SVD                     & 183.17 & 0.3077 & 0.6367 & 0.0766 & 0.9584 & 0.1150 & 0.8714 & 166.84 & 0.2504 & 0.6487 & 0.0755 & 0.9570 & 0.1201 & 0.8521 \\
 & W-SVD                   & 183.17 & 0.3156 & 0.5637 & 0.0672 & 0.9574 & 0.1092 & 0.8873 & 166.84 & 0.2514 & 0.6343 & 0.0683 & 0.8954 & 0.0761 & 0.9512 \\
 & \textbf{SVD$^3$}           & 183.17 & \cellcolor[HTML]{E4F9F9}{\textbf{0.2613}} & \cellcolor[HTML]{E4F9F9}{\textbf{0.6570}} & \cellcolor[HTML]{E4F9F9}{\textbf{0.0548}} & \cellcolor[HTML]{E4F9F9}{\textbf{0.9763}} & \cellcolor[HTML]{E4F9F9}{\textbf{0.0782}} & \cellcolor[HTML]{E4F9F9}{\textbf{0.9406}} & 166.84 & \cellcolor[HTML]{E4F9F9}{\textbf{0.2053}} & \cellcolor[HTML]{E4F9F9}{\textbf{0.7207}} & \cellcolor[HTML]{E4F9F9}{\textbf{0.0457}} & \cellcolor[HTML]{E4F9F9}{\textbf{0.9801}} & \cellcolor[HTML]{E4F9F9}{\textbf{0.0536}} & \cellcolor[HTML]{E4F9F9}{\textbf{0.9769}} \\
\midrule
\multirow{4}{*}{80\%}
 & SVD                     & 167.39 & 0.4242 & 0.5197 & 0.1812 & 0.7629 & 0.1649 & 0.7495 & 155.00 & 0.2895 & 0.6186 & 0.0873 & 0.9245 & 0.1494 & 0.7767 \\
 & W-SVD                   & 167.39 & 0.3381 & 0.5209 & 0.0764 & 0.9308 & 0.1617 & 0.7588 & 155.00 & 0.3218 & 0.5965 & 0.0685 & 0.9530 & 0.1057 & 0.8859 \\
 & \textbf{SVD$^3$}           & 167.39 & \cellcolor[HTML]{E4F9F9}{\textbf{0.3077}} & \cellcolor[HTML]{E4F9F9}{\textbf{0.6366}} & \cellcolor[HTML]{E4F9F9}{\textbf{0.0672}} & \cellcolor[HTML]{E4F9F9}{\textbf{0.9583}} & \cellcolor[HTML]{E4F9F9}{\textbf{0.1091}} & \cellcolor[HTML]{E4F9F9}{\textbf{0.8872}} & 155.00 & \cellcolor[HTML]{E4F9F9}{\textbf{0.2081}} & \cellcolor[HTML]{E4F9F9}{\textbf{0.6763}} & \cellcolor[HTML]{E4F9F9}{\textbf{0.0577}} & \cellcolor[HTML]{E4F9F9}{\textbf{0.9744}} & \cellcolor[HTML]{E4F9F9}{\textbf{0.0761}} & \cellcolor[HTML]{E4F9F9}{\textbf{0.9513}} \\
\bottomrule
\end{tabular}%
}
\end{table*}

\begin{table*}[t]
\centering
\caption{\textbf{Camera Pose Estimation results.} We report ATE, RPE-t, and RPE-r. The \colorbox[HTML]{E4F9F9}{\textbf{best}} results are highlighted.}
\label{tab:camera}
\renewcommand{\arraystretch}{1.05}
\setlength{\tabcolsep}{3pt}
\resizebox{\textwidth}{!}{%
\begin{tabular}{cl c ccc ccc ccc c ccc ccc ccc}
\toprule
& & \multicolumn{10}{c}{\textbf{VGGT}} & \multicolumn{10}{c}{\textbf{$\pi^3$}} \\
\cmidrule(lr){3-12} \cmidrule(lr){13-22}
& & & \multicolumn{3}{c}{\textbf{Sintel}} & \multicolumn{3}{c}{\textbf{TUM}} & \multicolumn{3}{c}{\textbf{ScanNet}} & & \multicolumn{3}{c}{\textbf{Sintel}} & \multicolumn{3}{c}{\textbf{TUM}} & \multicolumn{3}{c}{\textbf{ScanNet}} \\
\cmidrule(lr){4-6} \cmidrule(lr){7-9} \cmidrule(lr){10-12} \cmidrule(lr){14-16} \cmidrule(lr){17-19} \cmidrule(lr){20-22}
$\alpha$ & \textbf{Model} & \textbf{GFLOPs} & ATE$\downarrow$ & RPE-t$\downarrow$ & RPE-r$\downarrow$ & ATE$\downarrow$ & RPE-t$\downarrow$ & RPE-r$\downarrow$ & ATE$\downarrow$ & RPE-t$\downarrow$ & RPE-r$\downarrow$ & \textbf{GFLOPs} & ATE$\downarrow$ & RPE-t$\downarrow$ & RPE-r$\downarrow$ & ATE$\downarrow$ & RPE-t$\downarrow$ & RPE-r$\downarrow$ & ATE$\downarrow$ & RPE-t$\downarrow$ & RPE-r$\downarrow$ \\
\midrule
- & Original & 293.65 & 0.1665 & 0.0607 & 0.4942 & 0.0121 & 0.0103 & 0.3116 & 0.0357 & 0.0152 & 0.3810 & 249.70 & 0.0732 & 0.0391 & 0.2767 & 0.0142 & 0.0089 & 0.3119 & 0.0305 & 0.0126 & 0.3464 \\
\midrule
\multirow{4}{*}{60\%}
 & SVD                     & 198.95 & \cellcolor[HTML]{E4F9F9}{\textbf{0.1571}} & 0.0719 & 0.7417 & 0.0180 & 0.0128 & 0.3354 & 0.0488 & 0.0199 & 0.4943 & 178.67 & 0.1340 & 0.0607 & 0.4988 & 0.0194 & 0.0126 & 0.3352 & 0.0404 & 0.0165 & 0.4093 \\
 & W-SVD                   & 198.95 & 0.1876 & 0.1013 & 0.7528 & 0.0254 & 0.0129 & 0.3512 & 0.0522 & 0.0210 & 0.7019 & 178.67 & 0.1061 & 0.0473 & 0.3220 & 0.0171 & 0.0109 & 0.3114 & 0.0371 & 0.0145 & 0.3746 \\
 & \textbf{SVD$^3$}           & 198.95 & 0.1626 & \cellcolor[HTML]{E4F9F9}{\textbf{0.0697}} & \cellcolor[HTML]{E4F9F9}{\textbf{0.6683}} & \cellcolor[HTML]{E4F9F9}{\textbf{0.0136}} & \cellcolor[HTML]{E4F9F9}{\textbf{0.0106}} & \cellcolor[HTML]{E4F9F9}{\textbf{0.3095}} & \cellcolor[HTML]{E4F9F9}{\textbf{0.0389}} & \cellcolor[HTML]{E4F9F9}{\textbf{0.0168}} & \cellcolor[HTML]{E4F9F9}{\textbf{0.4062}} & 178.67 & \cellcolor[HTML]{E4F9F9}{\textbf{0.0936}} & \cellcolor[HTML]{E4F9F9}{\textbf{0.0409}} & \cellcolor[HTML]{E4F9F9}{\textbf{0.2832}} & \cellcolor[HTML]{E4F9F9}{\textbf{0.0137}} & \cellcolor[HTML]{E4F9F9}{\textbf{0.0093}} & \cellcolor[HTML]{E4F9F9}{\textbf{0.3081}} & \cellcolor[HTML]{E4F9F9}{\textbf{0.0332}} & \cellcolor[HTML]{E4F9F9}{\textbf{0.0136}} & \cellcolor[HTML]{E4F9F9}{\textbf{0.3588}} \\
\midrule
\multirow{4}{*}{70\%}
 & SVD                     & 183.17 & 0.1982 & 0.0957 & \cellcolor[HTML]{E4F9F9}{\textbf{0.6069}} & 0.0284 & 0.0172 & 0.4076 & 0.0694 & 0.0289 & 0.7950 & 166.84 & 0.1740 & 0.0716 & 0.6161 & 0.0453 & 0.0199 & 0.4175 & 0.0607 & 0.0207 & 0.5323 \\
 & W-SVD                   & 183.17 & 0.2446 & 0.0871 & 0.9075 & 0.0439 & 0.0163 & 0.4252 & 0.0826 & 0.0250 & 0.8725 & 166.84 & \cellcolor[HTML]{E4F9F9}{\textbf{0.1034}} & 0.0569 & 0.3854 & 0.0297 & 0.0140 & 0.3248 & 0.0495 & 0.0165 & 0.4136 \\
 & \textbf{SVD$^3$}           & 183.17 & \cellcolor[HTML]{E4F9F9}{\textbf{0.1516}} & \cellcolor[HTML]{E4F9F9}{\textbf{0.0654}} & 0.7110 & \cellcolor[HTML]{E4F9F9}{\textbf{0.0153}} & \cellcolor[HTML]{E4F9F9}{\textbf{0.0112}} & \cellcolor[HTML]{E4F9F9}{\textbf{0.3182}} & \cellcolor[HTML]{E4F9F9}{\textbf{0.0421}} & \cellcolor[HTML]{E4F9F9}{\textbf{0.0177}} & \cellcolor[HTML]{E4F9F9}{\textbf{0.4463}} & 166.84 & 0.1064 & \cellcolor[HTML]{E4F9F9}{\textbf{0.0467}} & \cellcolor[HTML]{E4F9F9}{\textbf{0.3203}} & \cellcolor[HTML]{E4F9F9}{\textbf{0.0171}} & \cellcolor[HTML]{E4F9F9}{\textbf{0.0108}} & \cellcolor[HTML]{E4F9F9}{\textbf{0.3109}} & \cellcolor[HTML]{E4F9F9}{\textbf{0.0337}} & \cellcolor[HTML]{E4F9F9}{\textbf{0.0144}} & \cellcolor[HTML]{E4F9F9}{\textbf{0.3693}} \\
\midrule
\multirow{4}{*}{80\%}
 & SVD                     & 167.39 & 0.2527 & 0.1441 & 1.0020 & 0.1125 & 0.0579 & 1.0021 & 0.1476 & 0.0519 & 2.0569 & 155.00 & 0.1956 & 0.0773 & 0.7284 & 0.0509 & 0.0190 & 0.3945 & 0.0743 & 0.0212 & 0.5494 \\
 & W-SVD                   & 167.39 & 0.2789 & 0.1024 & 1.0472 & 0.0668 & 0.0238 & 0.5779 & 0.1418 & 0.0363 & 1.3518 & 155.00 & 0.1864 & 0.0658 & 0.5424 & 0.0409 & 0.0155 & 0.3612 & 0.0856 & 0.0212 & 0.6763 \\
 & \textbf{SVD$^3$}           & 167.39 & \cellcolor[HTML]{E4F9F9}{\textbf{0.1571}} & \cellcolor[HTML]{E4F9F9}{\textbf{0.0719}} & \cellcolor[HTML]{E4F9F9}{\textbf{0.7417}} & \cellcolor[HTML]{E4F9F9}{\textbf{0.0180}} & \cellcolor[HTML]{E4F9F9}{\textbf{0.0128}} & \cellcolor[HTML]{E4F9F9}{\textbf{0.3354}} & \cellcolor[HTML]{E4F9F9}{\textbf{0.0488}} & \cellcolor[HTML]{E4F9F9}{\textbf{0.0199}} & \cellcolor[HTML]{E4F9F9}{\textbf{0.4943}} & 155.00 & \cellcolor[HTML]{E4F9F9}{\textbf{0.1034}} & \cellcolor[HTML]{E4F9F9}{\textbf{0.0568}} & \cellcolor[HTML]{E4F9F9}{\textbf{0.3839}} & \cellcolor[HTML]{E4F9F9}{\textbf{0.0194}} & \cellcolor[HTML]{E4F9F9}{\textbf{0.0126}} & \cellcolor[HTML]{E4F9F9}{\textbf{0.3246}} & \cellcolor[HTML]{E4F9F9}{\textbf{0.0404}} & \cellcolor[HTML]{E4F9F9}{\textbf{0.0165}} & \cellcolor[HTML]{E4F9F9}{\textbf{0.4093}} \\
\bottomrule
\end{tabular}%
}
\end{table*}
\subsubsection{Depth Estimation}
For both monocular depth and video depth estimation tasks, we report results on the most commonly used
benchmark datasets: Sintel~\cite{sintel}, Bonn~\cite{bonn}, and KITTI~\cite{kitti}. For video depth estimation, we use the first frame as a lightweight proxy for sequence-level complexity because frames within a sequence generally represent the same underlying scene. This design also enables the retention ratio to be determined immediately without pre-scanning the full sequence.

\autoref{tab:monodepth} and \autoref{tab:videodepth} show that our data-adaptive strategy consistently outperforms fixed-compression baselines across different compression budgets. At a compression ratio of 60\%, our adaptive variants achieve lower Absolute Relative Error and maintain higher $\delta < 1.25$ accuracy across most datasets by more conservatively compressing harder samples. When the compression ratio increases to 70\% and 80\%, the performance difference becomes more pronounced since scenes deteriorate rapidly under aggressive compression. For instance, when the compression level is raised from 60\% to 70\%, the Absolute Relative Error of plain SVD rises from 0.40 to 0.47. Fixed-compression methods experience noticeable degradation in both error and accuracy, while the adaptive strategy maintains substantially better depth quality. This behavior is consistently observed in both monocular and video depth estimation settings.

\begin{table*}[t]
\centering
\caption{\textbf{Sparse Point Map Estimation results.} We report GFLOPs, Acc, Comp, and NC. The \colorbox[HTML]{E4F9F9}{\textbf{best}} results are highlighted.}
\label{tab:sparse}
\renewcommand{\arraystretch}{1.05}
\setlength{\tabcolsep}{3pt}
\resizebox{\textwidth}{!}{%
\begin{tabular}{cl c ccc ccc c ccc ccc}
\toprule
& & \multicolumn{7}{c}{\textbf{VGGT}} & \multicolumn{7}{c}{\textbf{$\pi^3$}} \\
\cmidrule(lr){3-9} \cmidrule(lr){10-16}
& & & \multicolumn{3}{c}{\textbf{7scenes}} & \multicolumn{3}{c}{\textbf{NRGBD}} & & \multicolumn{3}{c}{\textbf{7scenes}} & \multicolumn{3}{c}{\textbf{NRGBD}} \\
\cmidrule(lr){4-6} \cmidrule(lr){7-9} \cmidrule(lr){11-13} \cmidrule(lr){14-16}
$\alpha$ & \textbf{Model} & \textbf{GFLOPs} & Acc$\downarrow$ & Comp$\downarrow$ & NC$\uparrow$ & Acc$\downarrow$ & Comp$\downarrow$ & NC$\uparrow$ & \textbf{GFLOPs} & Acc$\downarrow$ & Comp$\downarrow$ & NC$\uparrow$ & Acc$\downarrow$ & Comp$\downarrow$ & NC$\uparrow$ \\
\midrule
- & Original & 293.65 & 0.0446 & 0.0637 & 0.7617 & 0.0527 & 0.0674 & 0.8957 & 249.70 & 0.0469 & 0.0736 & 0.7413 & 0.0239 & 0.0282 & 0.9086 \\
\midrule
\multirow{4}{*}{60\%}
 & SVD                     & 198.95 & 0.0797 & 0.1130 & 0.7343 & 0.0452 & 0.0553 & 0.8843 & 178.67 & 0.0553 & 0.0823 & 0.7307 & 0.0392 & 0.0431 & 0.8713 \\
 & W-SVD                   & 198.95 & 0.0743 & 0.1140 & 0.7332 & 0.0478 & 0.0589 & 0.8806 & 178.67 & 0.0558 & 0.0886 & 0.7298 & 0.0829 & 0.0999 & 0.8396 \\
 & \textbf{SVD$^3$}           & 198.95 & \cellcolor[HTML]{E4F9F9}{\textbf{0.0615}} & \cellcolor[HTML]{E4F9F9}{\textbf{0.0909}} & \cellcolor[HTML]{E4F9F9}{\textbf{0.7417}} & \cellcolor[HTML]{E4F9F9}{\textbf{0.0360}} & \cellcolor[HTML]{E4F9F9}{\textbf{0.0453}} & \cellcolor[HTML]{E4F9F9}{\textbf{0.8967}} & 178.67 & \cellcolor[HTML]{E4F9F9}{\textbf{0.0521}} & \cellcolor[HTML]{E4F9F9}{\textbf{0.0804}} & \cellcolor[HTML]{E4F9F9}{\textbf{0.7362}} & \cellcolor[HTML]{E4F9F9}{\textbf{0.0316}} & \cellcolor[HTML]{E4F9F9}{\textbf{0.0359}} & \cellcolor[HTML]{E4F9F9}{\textbf{0.8883}} \\
\midrule
\multirow{4}{*}{70\%}
 & SVD                     & 183.17 & 0.0850 & 0.1458 & 0.7256 & 0.0609 & 0.0709 & 0.8619 & 166.84 & 0.0618 & 0.0894 & 0.7183 & 0.0540 & 0.0589 & 0.8428 \\
 & W-SVD                   & 183.17 & 0.0774 & 0.1438 & 0.7229 & 0.1141 & 0.1509 & 0.8266 & 166.84 & 0.0642 & \cellcolor[HTML]{E4F9F9}{\textbf{0.0794}} & 0.7306 & 0.0946 & 0.1195 & 0.8139 \\
 & \textbf{SVD$^3$}           & 183.17 & \cellcolor[HTML]{E4F9F9}{\textbf{0.0739}} & \cellcolor[HTML]{E4F9F9}{\textbf{0.1137}} & \cellcolor[HTML]{E4F9F9}{\textbf{0.7328}} & \cellcolor[HTML]{E4F9F9}{\textbf{0.0478}} & \cellcolor[HTML]{E4F9F9}{\textbf{0.0590}} & \cellcolor[HTML]{E4F9F9}{\textbf{0.8808}} & 166.84 & \cellcolor[HTML]{E4F9F9}{\textbf{0.0524}} & 0.0821 & \cellcolor[HTML]{E4F9F9}{\textbf{0.7326}} & \cellcolor[HTML]{E4F9F9}{\textbf{0.0389}} & \cellcolor[HTML]{E4F9F9}{\textbf{0.0428}} & \cellcolor[HTML]{E4F9F9}{\textbf{0.8720}} \\
\midrule
\multirow{4}{*}{80\%}
 & SVD                     & 167.39 & 0.1178 & 0.2274 & 0.6827 & 0.1768 & 0.2412 & 0.7579 & 155.00 & 0.0929 & 0.1582 & 0.6560 & 0.1372 & 0.1782 & 0.7320 \\
 & W-SVD                   & 167.39 & 0.0980 & 0.2331 & 0.6937 & 0.1880 & 0.3469 & 0.7588 & 155.00 & 0.0749 & 0.1332 & 0.7059 & 0.1476 & 0.1748 & 0.7668 \\
 & \textbf{SVD$^3$}           & 167.39 & \cellcolor[HTML]{E4F9F9}{\textbf{0.0766}} & \cellcolor[HTML]{E4F9F9}{\textbf{0.1432}} & \cellcolor[HTML]{E4F9F9}{\textbf{0.7229}} & \cellcolor[HTML]{E4F9F9}{\textbf{0.1141}} & \cellcolor[HTML]{E4F9F9}{\textbf{0.1510}} & \cellcolor[HTML]{E4F9F9}{\textbf{0.8265}} & 155.00 & \cellcolor[HTML]{E4F9F9}{\textbf{0.0634}} & \cellcolor[HTML]{E4F9F9}{\textbf{0.0792}} & \cellcolor[HTML]{E4F9F9}{\textbf{0.7312}} & \cellcolor[HTML]{E4F9F9}{\textbf{0.0945}} & \cellcolor[HTML]{E4F9F9}{\textbf{0.1192}} & \cellcolor[HTML]{E4F9F9}{\textbf{0.8138}} \\
\bottomrule
\end{tabular}%
}
\vspace{-10pt}
\end{table*}

\begin{table*}[t]
\centering
\caption{\textbf{Dense Point Map Estimation results.} We report GFLOPs, Acc, Comp, and NC. The \colorbox[HTML]{E4F9F9}{\textbf{best}} results are highlighted.}
\label{tab:dense}
\renewcommand{\arraystretch}{1.05}
\setlength{\tabcolsep}{3pt}
\resizebox{\textwidth}{!}{%
\begin{tabular}{cl c ccc ccc c ccc ccc}
\toprule
& & \multicolumn{7}{c}{\textbf{VGGT}} & \multicolumn{7}{c}{\textbf{$\pi^3$}} \\
\cmidrule(lr){3-9} \cmidrule(lr){10-16}
& & & \multicolumn{3}{c}{\textbf{7scenes}} & \multicolumn{3}{c}{\textbf{NRGBD}} & & \multicolumn{3}{c}{\textbf{7scenes}} & \multicolumn{3}{c}{\textbf{NRGBD}} \\
\cmidrule(lr){4-6} \cmidrule(lr){7-9} \cmidrule(lr){11-13} \cmidrule(lr){14-16}
$\alpha$ & \textbf{Model} & \textbf{GFLOPs} & Acc$\downarrow$ & Comp$\downarrow$ & NC$\uparrow$ & Acc$\downarrow$ & Comp$\downarrow$ & NC$\uparrow$ & \textbf{GFLOPs} & Acc$\downarrow$ & Comp$\downarrow$ & NC$\uparrow$ & Acc$\downarrow$ & Comp$\downarrow$ & NC$\uparrow$ \\
\midrule
- & Original & 293.65 & 0.0191 & 0.0305 & 0.6913 & 0.0143 & 0.0161 & 0.8898 & 249.70 & 0.0158 & 0.0220 & 0.6886 & 0.0129 & 0.0136 & 0.8739 \\
\midrule
\multirow{4}{*}{60\%}
 & SVD                     & 198.95 & 0.0199 & 0.0331 & \cellcolor[HTML]{E4F9F9}{\textbf{0.6913}} & 0.0266 & 0.0252 & 0.8469 & 178.67 & 0.0194 & 0.0239 & 0.6808 & 0.0298 & 0.0237 & 0.8259 \\
 & W-SVD                   & 198.95 & 0.0229 & 0.0338 & 0.6865 & 0.0309 & 0.0278 & 0.8419 & 178.67 & 0.0193 & 0.0231 & 0.6821 & 0.0278 & 0.0218 & 0.8299 \\
 & \textbf{SVD$^3$}           & 198.95 & \cellcolor[HTML]{E4F9F9}{\textbf{0.0189}} & \cellcolor[HTML]{E4F9F9}{\textbf{0.0299}} & 0.6883 & \cellcolor[HTML]{E4F9F9}{\textbf{0.0225}} & \cellcolor[HTML]{E4F9F9}{\textbf{0.0216}} & \cellcolor[HTML]{E4F9F9}{\textbf{0.8512}} & 178.67 & \cellcolor[HTML]{E4F9F9}{\textbf{0.0178}} & \cellcolor[HTML]{E4F9F9}{\textbf{0.0227}} & \cellcolor[HTML]{E4F9F9}{\textbf{0.6827}} & \cellcolor[HTML]{E4F9F9}{\textbf{0.0213}} & \cellcolor[HTML]{E4F9F9}{\textbf{0.0182}} & \cellcolor[HTML]{E4F9F9}{\textbf{0.8308}} \\
\midrule
\multirow{4}{*}{70\%}
 & SVD                     & 183.17 & 0.0302 & 0.0413 & 0.6880 & 0.0405 & 0.0351 & 0.8298 & 166.84 & 0.0275 & 0.0307 & 0.6703 & 0.0483 & 0.0361 & 0.8015 \\
 & W-SVD                   & 183.17 & 0.0339 & 0.0456 & 0.6834 & 0.0475 & 0.0437 & 0.8207 & 166.84 & 0.0234 & 0.0253 & \cellcolor[HTML]{E4F9F9}{\textbf{0.6830}} & 0.0460 & 0.0335 & 0.8123 \\
 & \textbf{SVD$^3$}           & 183.17 & \cellcolor[HTML]{E4F9F9}{\textbf{0.0229}} & \cellcolor[HTML]{E4F9F9}{\textbf{0.0337}} & \cellcolor[HTML]{E4F9F9}{\textbf{0.6911}} & \cellcolor[HTML]{E4F9F9}{\textbf{0.0309}} & \cellcolor[HTML]{E4F9F9}{\textbf{0.0277}} & \cellcolor[HTML]{E4F9F9}{\textbf{0.8421}} & 166.84 & \cellcolor[HTML]{E4F9F9}{\textbf{0.0193}} & \cellcolor[HTML]{E4F9F9}{\textbf{0.0231}} & 0.6824 & \cellcolor[HTML]{E4F9F9}{\textbf{0.0278}} & \cellcolor[HTML]{E4F9F9}{\textbf{0.0217}} & \cellcolor[HTML]{E4F9F9}{\textbf{0.8303}} \\
\midrule
\multirow{4}{*}{80\%}
 & SVD                     & 167.39 & 0.0677 & 0.0910 & 0.6698 & 0.1058 & 0.0920 & 0.7664 & 155.00 & 0.0502 & 0.0435 & 0.6295 & 0.1001 & 0.0732 & 0.7162 \\
 & W-SVD                   & 167.39 & 0.0713 & 0.1038 & 0.6664 & 0.1125 & 0.1196 & 0.7622 & 155.00 & 0.0368 & 0.0394 & 0.6704 & 0.0843 & 0.0635 & 0.7775 \\
 & \textbf{SVD$^3$}           & 167.39 & \cellcolor[HTML]{E4F9F9}{\textbf{0.0338}} & \cellcolor[HTML]{E4F9F9}{\textbf{0.0456}} & \cellcolor[HTML]{E4F9F9}{\textbf{0.6837}} & \cellcolor[HTML]{E4F9F9}{\textbf{0.0475}} & \cellcolor[HTML]{E4F9F9}{\textbf{0.0437}} & \cellcolor[HTML]{E4F9F9}{\textbf{0.8205}} & 155.00 & \cellcolor[HTML]{E4F9F9}{\textbf{0.0234}} & \cellcolor[HTML]{E4F9F9}{\textbf{0.0253}} & \cellcolor[HTML]{E4F9F9}{\textbf{0.6831}} & \cellcolor[HTML]{E4F9F9}{\textbf{0.0459}} & \cellcolor[HTML]{E4F9F9}{\textbf{0.0335}} & \cellcolor[HTML]{E4F9F9}{\textbf{0.8122}} \\
\bottomrule
\end{tabular}}
\end{table*}
\subsubsection{Camera Pose Estimation}
For camera pose estimation, we report results on widely used benchmark datasets including Sintel~\cite{sintel}, TUM~\cite{TUM}, and ScanNet~\cite{scannet}.  Experiments are conducted on both VGGT~\cite{VGGT} and $\pi^3$~\cite{Pi3} under three compression ratios and we compare fixed-compression baselines against our data-adaptive variants. \autoref{tab:camera} shows that our data-adaptive strategy consistently outperforms fixed-compression baselines across different compression levels: at a compression ratio of 60\%, the adaptive variants already achieve lower ATE and reduced relative pose errors across most datasets. The improvements are particularly evident in translational and rotational drift, indicating that adaptive compression-ratio allocation better preserves geometric consistency. As the compression ratio increases to 70\% and 80\%, the performance gap becomes more substantial since complex samples indeed require higher retention ratio to prevent performance collapse. Fixed-compression methods suffer from significant trajectory degradation under aggressive truncation, while our adaptive strategy maintains stronger global alignment and lower drift.




\begin{figure}[t]
    \centering \includegraphics[width=1.0\linewidth]{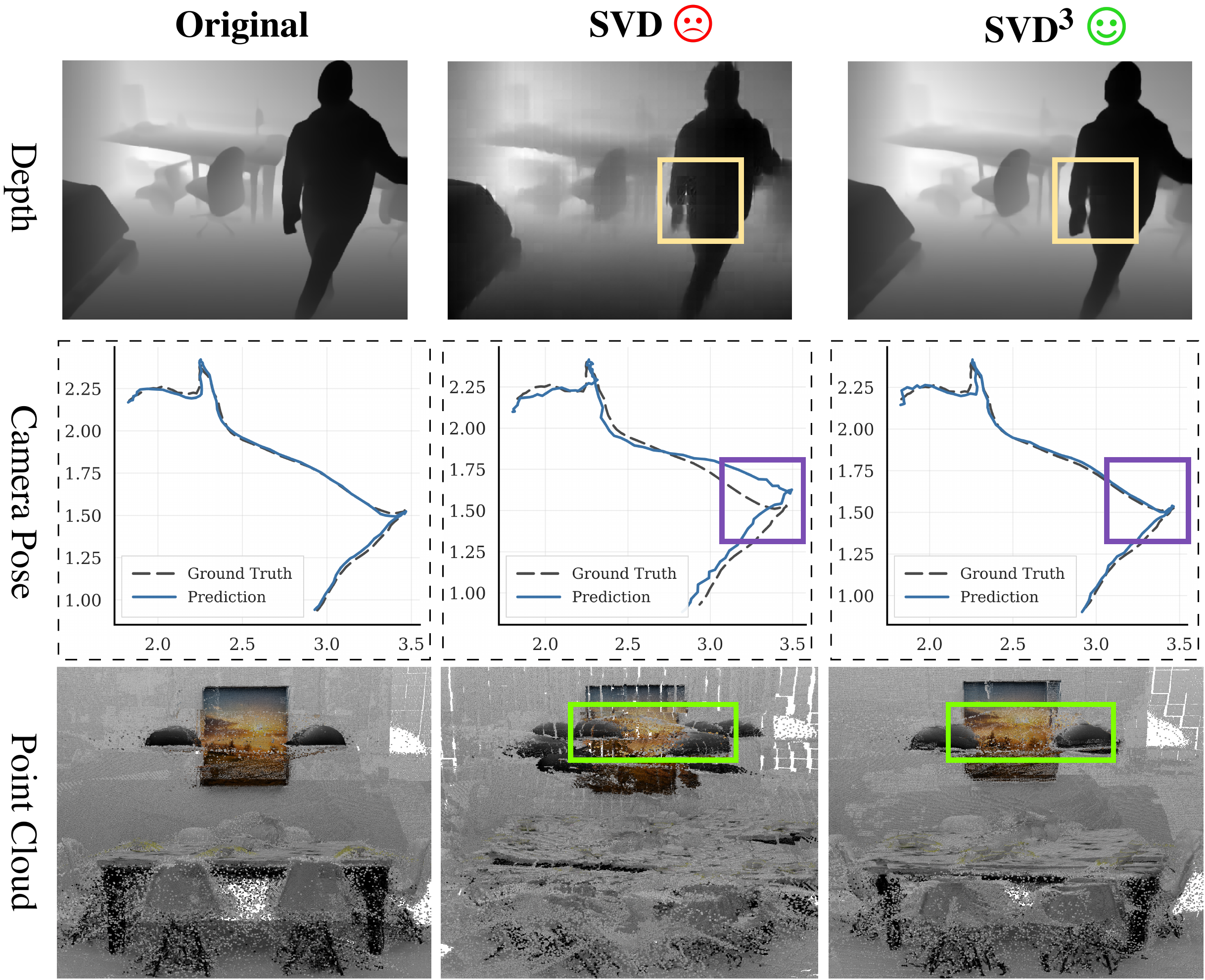}
    \caption{\textbf{Qualitative examples of video depth estimation, camera pose estimation, and point cloud reconstruction}. Our data-adaptive method produces more stable depth results in high-complexity regions, preserves better alignment against the ground truth trajectory, and reconstructs more complete geometry.}
    \label{fig:quad}
    \vspace{-15pt}
\end{figure}

\subsubsection{Point Cloud Reconstruction}
For both sparse and dense point map estimation, we report results on two commonly used benchmark datasets: 7-Scenes~\cite{7scenes} and NRGBD~\cite{NRGBD}. We compare fixed-compression baselines against our data-adaptive variants under comparable GFLOPs budgets. \autoref{tab:sparse} and \autoref{tab:dense} summarize the results. At a compression ratio of 60\%, the adaptive variants already achieve lower reconstruction error and improved normal consistency across most datasets. The improvements are particularly evident in completeness and surface alignment, indicating that adaptive compression better preserves fine-grained geometric structure. As the compression ratio increases to 70\% and 80\%, the performance gap becomes more stark. Fixed-compression methods suffer from noticeable degradation in both geometric accuracy and coverage, while the adaptive strategy maintains more stable reconstruction quality.

\subsection{Qualitative Examples}
\autoref{fig:quad} presents representative qualitative comparisons between the original model, fixed-compression baselines, and our data-adaptive approach across three tasks: camera pose estimation, depth estimation, and point cloud reconstruction. For camera pose estimation, fixed compression results in more trajectory drift than our adaptive variant. For depth estimation, fixed compression produces uncertain depth responses in high-complexity regions (particularly around human silhouettes and body regions), whereas our adaptive strategy maintains more consistent human and scene geometry, preserving clearer structural boundaries under compression. In point cloud reconstruction presented, aggressive fixed compression leads to incomplete surfaces, whereas the data-adaptive method reconstructs more complete geometry and maintains more faithful structural boundaries.
\subsection{Ablation Studies and Discussion}
In this section, we first present several important ablation studies regarding entropy-based offline calibration: we explore the potential of 1) integrating more visual representations to capture input complexity 2) implementing a continuous mapping between entropy and compute budget 3) ablating the entropy-guided approach with random selection. We also discuss efficiency gains in terms of average rank reduction.


\paragraph{Data Augmentation} 
Motivated by recent work on visual abstraction~\cite{VAT}, we explore whether augmenting raw-pixel entropy with simple visual-abstract representations could provide a stronger proxy for input complexity. Specifically, we construct auxiliary views of the input using standard image processing operators, including Otsu-based binarization and Canny edge detection. Shannon entropy is computed on each representation and normalized, and the resulting scores are aggregated via a simple summation to form an augmented complexity signal. However, the findings in \autoref{tab:ablation} indicate that, although richer representations may capture more spatial or structural details, the added complexity in their estimates does not translate into improved downstream performance in our scenario. In fact, simple first-order entropy statistics already offer an informative signal for adaptive compression.

\begin{table}[ht]
\centering
\vspace{-10pt}
\caption{\textbf{Raw ablation results for entropy calibration on Sintel video-depth and ScanNet camera-distance evaluation}. Lower is better for Rel, ATE, RPE trans, and RPE rot, while higher is better for $\delta < 1.25$.}
\vspace{5pt}
\label{tab:ablation}
\renewcommand{\arraystretch}{1.05}
\setlength{\tabcolsep}{3pt}
\adjustbox{width=1.0\linewidth}{
\begin{tabular}{cc cc ccc}
\toprule
& & \multicolumn{2}{c}{\textbf{video-depth: Sintel}} & \multicolumn{3}{c}{\textbf{camera-dist: ScanNet}} \\
\cmidrule(lr){3-4} \cmidrule(lr){5-7}
\textbf{Model} & \textbf{GFLOPs} & Rel$\downarrow$ & $\delta\!<\!1.25$$\uparrow$ & ATE$\downarrow$ & RPE trans$\downarrow$ & RPE rot$\downarrow$ \\
\midrule
\textbf{Original} & 155.00 & 0.2515 & 0.6348 & 0.0497 & 0.0165 & 0.4142 \\
Augmented & 155.00 & 0.2832 & 0.6266 & 0.0524 & 0.0169 & 0.4209 \\
fine-grained & 155.00 & 0.2567 & 0.6318 & 0.0516 & 0.0166 & 0.4223 \\
\bottomrule
\end{tabular}}
\vspace{-5pt}
\end{table}

\paragraph{Budget Mapping}
To explore whether a fine-grained, continuous mapping from input entropy to retention ratio provide more effective adaptive compression than discrete buckets, we try to replace the discrete regime assignment with a \textit{continuous} entropy to retention mapping. Given a normalized entropy score $s_{norm}(x)\in[0,1]$, we define the retention ratio as

\[
\mathrm{r}(x)
= r_{\min} + (r_{\max}-r_{\min})\,\sigma\!\bigl(\alpha\,(s_{norm}(x)-\beta)\bigr), 
\] where $\sigma(\cdot)$ denotes the sigmoid function. The slope parameter $\alpha$ controls the sharpness of the transition, while the offset $\beta$ is chosen to satisfy the global budget constraint on a calibration dataset.
Since $r(x)$ is a monotonic function, we simply solve for $\beta$ via binary search. Nevertheless, finer granularity in budget allocation does not automatically translate into better accuracy efficiency tradeoffs; stability in regime assignment appears to be more important than continuity in mapping.

\paragraph{Random assignment ablation} To isolate whether the gains arise from entropy-guided assignment rather than merely varying the retention ratio, we construct a random baseline that preserves the same ratio distribution as SVD$^3$ while randomly assigning ratios to input samples. As shown in Table 4, SVD$^3$ consistently improves over random assignment across both Sintel and KITTI, under the random seed 42. This demonstrates that the benefit stems from input-aware entropy guidance rather than ratio variation alone.
\begin{table}[ht]
\centering
\footnotesize
\vspace{-5pt}
\caption{Random assignment ablation.}
\label{tab:random_ablation}
\vspace{-5pt}
\adjustbox{width=0.49\textwidth}{
\begin{tabular}{ccccccccccc}
\toprule
& & \multicolumn{2}{c}{\textbf{Sintel}} & \multicolumn{2}{c}{\textbf{KITTI}} \\
\cmidrule(lr){3-4} \cmidrule(lr){5-6}
$\alpha$ & \textbf{Method} & Rel$\downarrow$ & $\delta\!<\!1.25$$\uparrow$ & Rel$\downarrow$ & $\delta\!<\!1.25$$\uparrow$\\
\midrule
-- & $\pi^3$ & 0.2796 & 0.9736 & 0.0591 & 0.9708 \\
\midrule
\multirow{2}{*}{60\%}  
 & \textbf{SVD$^3$} & \textbf{0.2708} & \textbf{0.6341} & \textbf{0.0634} & \textbf{0.9661}\\
 & seed@42 & 0.2847 & 0.6337 & 0.0822 & 0.9498 \\
\bottomrule
\end{tabular}}
\vspace{-5pt}
\end{table}

\paragraph{Average Rank Reduction} While GFLOPs measures computational cost, we additionally report the average rank reduction across all decoder layers of the $\pi^3$ model (\cref{tab:targets}), as shown in \cref{tab:rank}. Namely, we solve the following definition of retention ratio to derive the reduced rank $r$: $\rho=\frac{(m+n)r}{mn}$. We prioritize these hardware-independent metrics over latency, which is sensitive to system utilization (e.g., shared GPU usage). 
\begin{table}[ht]
    \centering
    \small
    \vspace{-5pt}
    \begin{minipage}[t]{0.48\linewidth}
        \centering
        \adjustbox{width=1.0\textwidth}{
        \begin{tabular}{lcc}
        \toprule
        \textbf{Target} & \textbf{Shape} & \textbf{\#} \\
        \midrule
        QKV projection    & $3072 \times 1024$ & 36 \\
        Output projection & $1024 \times 1024$ & 36 \\
        MLP FC1           & $4096 \times 1024$ & 36 \\
        MLP FC2           & $1024 \times 4096$ & 36 \\
        \bottomrule
        \end{tabular}}
        \vspace{-10pt}
        \caption{Decoder layers of $\pi^3$.}
        \vspace{-10pt}
        \label{tab:targets}
    \end{minipage}
    \hfill
    \begin{minipage}[t]{0.47\linewidth}
        \centering
        \adjustbox{width=1.0\textwidth}{
        \begin{tabular}{ccc}
        \toprule
            \textbf{Retention} &
            \textbf{\thead{GFLOPs\\(Comp./Orig.)}} &
            \textbf{\thead{Avg. Rank\\Reduction}} \\
        \midrule
            40\% & 178.67/249.70 & \textbf{71.5\%}$\downarrow$ \\
            30\% & 166.84/249.70 & \textbf{78.6\%}$\downarrow$ \\
            20\% & 155.00/249.70 & \textbf{85.8\%}$\downarrow$ \\
        \bottomrule
        \end{tabular}}
        \vspace{-10pt}
        \caption{Rank reduction.}
        \vspace{-10pt}
        \label{tab:rank}
    \end{minipage}
    \vspace{-15pt}
\end{table}

\section{Conclusion}
We propose an entropy-guided, data-adaptive compression framework for 3D geometry models that allocates compression based on input complexity measured by raw-pixel entropy, rather than using a uniform ratio. Experiments on monocular and video depth estimation, camera pose estimation, and point cloud reconstruction show that this simple, principled approach speeds up feedforward 3D inference without retraining, suggesting input-aware resource allocation can improve large-scale model efficiency.

\section*{ETHICAL IMPACT STATEMENT}
An ethics statement is not required for our work.
\newpage

{\small
\bibliographystyle{ieee}
\bibliography{main}
}

\end{document}